\documentclass[letterpaper]{article}
\IfFileExists{./aaai2027.sty}{%
  \def\ArxivResourcePrefix{}%
}{%
  \def\ArxivResourcePrefix{ArXiv-20261210/submission/}%
}
\makeatletter
\edef\input@path{{\ArxivResourcePrefix}}
\makeatother
\usepackage[preprint]{aaai2027}
\usepackage[hyphens]{url}
\usepackage{graphicx}
\usepackage{natbib}
\usepackage{caption}
\usepackage{booktabs}
\usepackage{amssymb}
\usepackage{amsmath}
\usepackage{array}
\usepackage{xcolor}
\usepackage{listings}
\newcolumntype{L}[1]{>{\raggedright\arraybackslash}p{#1}}
\graphicspath{{\ArxivResourcePrefix}}
\let\ArxivBibliography\bibliography
\renewcommand{\bibliography}[1]{\ArxivBibliography{\ArxivResourcePrefix#1}}
\let\ArxivBibliographyStyle\bibliographystyle
\renewcommand{\bibliographystyle}[1]{\ArxivBibliographyStyle{\ArxivResourcePrefix#1}}

\title{SEAL: An Auditable Evidence-Bottleneck Pipeline for Surgical Video Question Answering}
\author{
    Naixuan Huang\textsuperscript{\rm 1,4,\#},
    Huihui Fang\textsuperscript{\rm 2,\#},
    Ziyuan Yang\textsuperscript{\rm 1},
    Si Yong Yeo\textsuperscript{\rm 1,4},
    Zhiqi Shen\textsuperscript{\rm 2,3,*}
}
\affiliations{
    \textsuperscript{\rm 1}Lee Kong Chian School of Medicine, Nanyang Technological University, Singapore\\
    \textsuperscript{\rm 2}Alibaba--NTU Global e-Sustainability CorpLab (ANGEL), Nanyang Technological University, Singapore\\
    \textsuperscript{\rm 3}College of Computing and Data Science, Nanyang Technological University, Singapore\\
    \textsuperscript{\rm 4}Centre of AI in Medicine, Singapore\\
    \textsuperscript{\#}Equal Contribution\qquad\textsuperscript{*}Corresponding author
}

\begin{document}

\maketitle

\begin{abstract}
Surgical scene understanding is essential for training junior surgeons and supporting decision-making in surgical robotics. Recent advances in multimodal large language models (MLLMs) have driven the development of surgical video question answering (VQA). However, existing methods typically map a video-question pair directly to an answer through a single black-box forward pass, leaving visual evidence selection, evidence auditing, and reasoning hidden within opaque internal representations. Post-hoc explanations may expose plausible evidence after prediction, but they neither verify whether a correct answer is grounded in faithful evidence nor allow audited evidence to guide answer generation. To address this problem, we propose SEAL (Surgical Evidence Auditing pipeLine), an explicit evidence-bottleneck pipeline that decomposes the video-to-answer process into three auditable stages. First, we transform the original visual representations of surgical video clips into structured semantic evidence and task-specialized feature groups. Next, a question-aware evidence auditing module audits this evidence at both the semantic and feature levels, assessing the relevance, reliability, and feature utility of each piece of evidence for the current question and generating an inspectable structure cue. Finally, the VLM generates answers under the joint guidance of the visual clip and the audited structure cue. The structure cue is produced before the answer and directly participates in answer generation. Experiments on CataractVQA and PSI-AVA show that SEAL consistently improves overall performance, outperforming the strongest fine-tuned baselines by up to 7.74 percentage points in Overall Accuracy and 11.48 percentage points in Overall F1, while remaining effective across different answer models and input modalities, demonstrating its applicability to different surgical datasets and question taxonomies.
\end{abstract}

\begin{links}
    \link{Project page}{https://github.com/Nathan-Hwang/SEAL}
\end{links}

\begin{figure}[!t]
    \centering
    \includegraphics[width=\columnwidth]{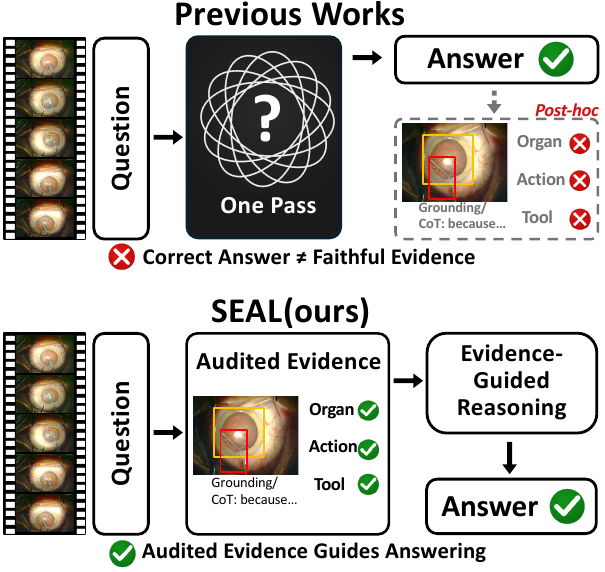}
    \caption{Motivation for SEAL. A correct answer from a one-pass surgical VQA model does not guarantee faithful supporting evidence. The model may instead rely on shortcuts rather than surgical cues and reasoning. SEAL instead audits surgical evidence before answering and uses the audited evidence to guide reasoning and answer generation.}
    \label{fig:motivation}
\end{figure}

\section{Introduction}
Surgical video question answering (VQA) is critical for surgeon training and decision support in surgical robotics~\cite{bai2025surgicalvqlaplus}. In recent years, multimodal large language models (MLLMs) have made significant progress in natural image and video understanding. Building on this progress, researchers have sought to extend MLLMs to broader medical applications~\cite{zhang2025medunifier,chen2026riha}, and have achieved promising performance in surgical scene understanding~\cite{jin2024surgicalllava,li2024llavasurg,wang2025surgicallvlm,wang2025endochat}. Most existing methods formulate surgical video reasoning as an end-to-end mapping process, largely overlooking the auditability of intermediate reasoning steps, which is critical for clinical interpretation, verification, and trust.

The main problem is that the model's evidence trace and reasoning chain remain hidden within its internal computation, making them difficult to audit and verify~\cite{jacovi2020faithfully,lanham2023faithfulness}. Moreover, training supervision typically considers only whether the final answer is correct and does not constrain the model to use the correct evidence and reason correctly. Even correct predictions may rely on shortcut correlations, annotation artifacts, or dataset-specific regularities rather than relevant anatomical structures, surgical actions, and temporal evidence. Therefore, the evidence and reasoning behind the answer remain unverifiable.

 To alleviate this issue, existing approaches often seek to improve auditability by exposing auxiliary visual or textual explanations. Such explanations are post hoc when they are produced separately from the prediction pathway and do not directly constrain the answer. Attention and grounding maps visualize evidence as localized image regions~\cite{selvaraju2017gradcam}, whereas chain-of-thought presents reasoning as a natural-language rationale~\cite{wei2022cot}. However, plausible explanations do not necessarily faithfully reflect the model's internal computation~\cite{jacovi2020faithfully}. Even a correct prediction may be accompanied by unfaithful visual evidence~\cite{selvaraju2019hint}, while its reasoning chain may be only a post-hoc rationalization~\cite{lanham2023faithfulness}, as shown in Figure~\ref{fig:motivation}. These limitations have motivated calls to move beyond reliance on post-hoc explanations~\cite{rudin2019stop}.


Hence, we reformulate surgical video reasoning as an explicit evidence-grounded clinical reasoning process, rather 
than a one-step mapping from a video–question pair to an answer. In contrast to post-hoc explanation methods, auditing is incorporated before answer generation. The model first identifies plausible surgical evidence, evaluates its relevance and reliability with respect to the question, and then uses the audited evidence to guide the final prediction. This design exposes the intermediate reasoning pathway and enables each stage to be independently evaluated.
As shown in Figure~\ref{fig:motivation}, the audited results guide and constrain answer generation, directly shaping the final prediction.

Specifically, we propose \textbf{\textit{SEAL}}~(\textbf{\textit{S}}urgical \textbf{\textit{E}}vidence \textbf{\textit{A}}uditing pipe\textbf{\textit{L}}ine), a framework that implements the above design in three stages. The first stage trains lightweight evidence branches on top of a frozen visual encoder, transforming implicit visual representations into structured semantic predictions and 
task-specialized feature groups. This makes the candidate evidence explicitly available for subsequent assessment. The second stage uses three complementary components to audit the first-stage semantic and feature outputs: the semantic question prior module estimates the relevance of different evidence types to the current question, the reliability module estimates the trustworthiness of semantic predictions using cross-evidence contextual consistency and predictive uncertainty, and the feature utility module selects feature streams useful for the current question from the task-specialized feature groups. These audit results are then organized into an inspectable structure cue. In the third stage, the VLM reasons under the joint guidance of the visual clip and the audited structure cue to generate the answer. SEAL thus provides a stage-wise inspectable evidence path while allowing audited intermediate results to directly shape the final prediction.

Our contributions can be summarized as follows:
\begin{itemize}
    \item We propose SEAL, which decomposes black-box surgical VQA into three auditable stages: evidence extraction, evidence auditing, and evidence-guided answer generation.
    \item We develop a heterogeneous evidence-learning mechanism that transforms shared visual representations into structured semantic predictions and task-specialized evidence feature groups.
    \item We introduce dual-level question-aware evidence auditing that assesses evidence relevance, reliability, and feature utility at the semantic and feature levels, with the resulting audit outputs directly guiding answer generation.
\end{itemize}

\section{Related Work}

\subsection{Task Evolution in Surgical Video Understanding}
Surgical video understanding has evolved from coarse-grained classification to fine-grained question answering. Early studies treated phase recognition and action-triplet recognition as separate closed-set classification tasks, including methods such as TMRNet and OperA~\cite{jin2021tmrnet,czempiel2021opera} for phase recognition, and Rendezvous and QDNet~\cite{nwoye2022rendezvous,lin2022qdnet} for action recognition. These methods predict fixed categories and do not require open-ended language understanding. As demand for interactive surgical assistance and training increased, surgical scene understanding was reformulated as visual question answering (VQA). This paradigm was established by general-domain benchmarks such as VQA v1/v2 and GQA~\cite{agrawal2016vqa,hudson2019gqa}, and later extended to surgery through Surgical-VQA and Surgical-VQLA~\cite{seenivasan2022surgicalvqa,bai2023surgicalvqlocalization}. Subsequent work strengthened visual grounding through image-region localization and instrument--tissue relation modeling~\cite{bai2023surgicalvqlocalization,yuan2024ssgvqa}. Meanwhile, inputs expanded from single frames to videos, enabling temporal evidence integration.

\subsection{Method Evolution Toward Surgical MLLMs}

Methods underwent a corresponding shift. Early deep classification networks, such as TMRNet and Rendezvous~\cite{jin2021tmrnet,nwoye2022rendezvous}, output fixed categories or structured tuples. HCT further unifies phase, step, action, and instrument prediction through hierarchical cross-task context~\cite{hao2025hct}. Research then turned to general multimodal large language models (MLLMs), typically composed of a visual encoder, an alignment module such as the Q-Former~\cite{li2023blip2}, Perceiver Resampler~\cite{alayrac2022flamingo}, or a linear projector~\cite{liu2023llava}, and an LLM. LLaVA and InstructBLIP first validated visual instruction tuning~\cite{liu2023llava,dai2023instructblip}. Stronger image and video MLLMs, such as Qwen3-VL and Video-LLaVA~\cite{bai2025qwen3vl,lin2024videollava}, subsequently extended these capabilities to open-ended image and video understanding.

Because these encoders are pretrained on natural images, they exhibit a clear domain gap with surgical imagery, which prompted the development of dedicated surgical MLLMs. Surgical-LLaVA folds classification annotations directly into instruction tuning~\cite{jin2024surgicalllava}, whereas Surgical-LVLM adds a bounding-box localization module~\cite{wang2025surgicallvlm}. LLaVA-Surg builds a 100K-scale Surg-QA dataset~\cite{li2024llavasurg}, while GP-VLS unifies several downstream tasks into a QA framework~\cite{schmidgall2024gpvls}. EndoChat introduces multi-scale visual-token interaction and visual-contrastive reasoning mechanisms and constructs the Surg-396K instruction dataset~\cite{wang2025endochat}, while SCAN introduces memory-augmented queries~\cite{hou2024scan}. SurgVidLM and SurgTEMP extend surgical MLLMs to video through multi-grained understanding and hierarchical memory~\cite{wang2026surgvidlm,surgtemp2026}, and Surgical AI Copilot embeds VQA within a larger surgical agent~\cite{surgicalaicopilot2026}. Yet these methods still generate answers through a single end-to-end forward pass, leaving visual recognition, evidence selection, and answer generation within an implicit process that cannot be inspected externally.

\subsection{The Black-Box VQA Paradigm and Missing Auditability}

This black-box issue is not about whether the model can produce a correct answer, but whether that answer truly comes from relevant, reliable, and checkable visual evidence. VQA is typically a one-shot, end-to-end forward pass, so which evidence was used and whether it is reliable are compressed into an inseparable computation. VQA-CP shows that models may over-rely on question-answer priors instead of image content~\cite{agrawal2018vqacp}, while HINT shows that even correct predictions can attend to the wrong evidence~\cite{selvaraju2019hint}. Stated explanations are no more trustworthy. Chain-of-thought text can be a post-hoc rationalization~\cite{lanham2023faithfulness}, and models can fabricate plausible explanations after biased cues are introduced~\cite{turpin2023unfaithful}. Prior work introduces explicit intermediate reasoning through chain-of-thought prompting~\cite{wei2022cot}, STAIR~\cite{kuang2024stair}, and MoReVQA~\cite{min2024morevqa}; other work models answer reliability separately~\cite{whitehead2022reliablevqa,khan2024consistency}. These efforts confirm that the lack of auditability in one-shot VQA is a recognized problem in the general domain. Surgical video QA remains largely unexplored in this direction, which is the gap addressed by our work.

\begin{figure*}[!t]
\centering
\includegraphics[width=0.98\textwidth]{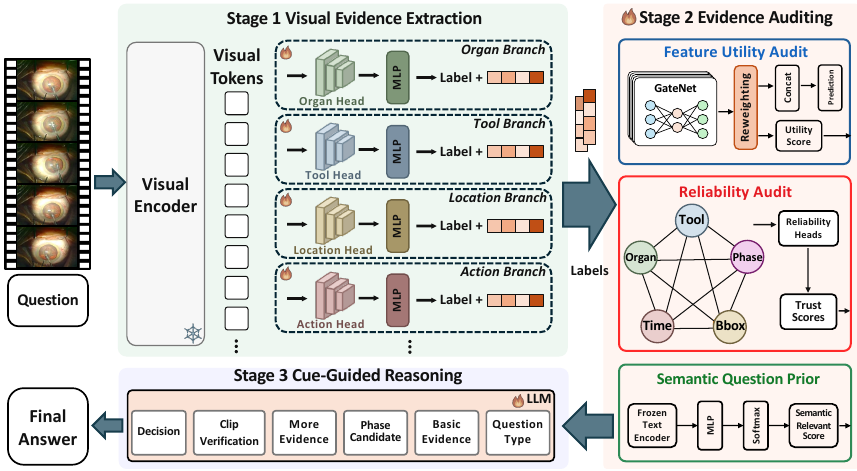}
\caption{Overview of SEAL. The pipeline decomposes black-box surgical VQA into three auditable stages: structured visual evidence extraction, question-aware evidence auditing, and structure-cue-guided answer generation.}
\label{fig:main-method}
\end{figure*}

\section{Method}

\subsection{Problem Formulation and Overview}

Given a surgical visual input \(V\), represented by an image or a short video clip, a natural-language question \(q\), and its ground-truth answer \(y\), surgical VQA aims to predict an answer \(\hat{y}\). Existing methods~\cite{seenivasan2022surgicalvqa,jin2024surgicalllava} typically use an end-to-end VQA model \(f\) to learn the direct mapping \(\hat{y}=f(V,q)\), leaving heterogeneous visual cues entangled in an implicit representation and providing no explicit mechanism to assess their relevance or reliability. To address these limitations, we introduce SEAL, an explicit evidence-bottleneck pipeline with three stages (Figure~\ref{fig:main-method}). In Stage 1, the evidence extractor \(g_{\mathrm{ext}}\) transforms the visual input into evidence \(\mathcal{E}=g_{\mathrm{ext}}(V)\) at both the semantic and feature levels. In Stage 2, the evidence auditor \(g_{\mathrm{audit}}\) audits this evidence conditioned on the question \(q\), producing a structure cue \(C=g_{\mathrm{audit}}(\mathcal{E},q)\). In Stage 3, the answer generator \(g_{\mathrm{ans}}\) combines the visual input, question, and cue to predict the answer \(\hat{y}=g_{\mathrm{ans}}(V,q,C)\). The overall prediction process can therefore be written as \(\hat{y}=g_{\mathrm{ans}}\!\left(V,q,g_{\mathrm{audit}}(g_{\mathrm{ext}}(V),q)\right)\). The final answer is thus grounded in inspectable and verifiable intermediate evidence rather than produced solely by a black-box mapping.

\subsection{Surgical Visual Evidence Extraction and Feature Disentanglement}

The first stage aims to transform the visual representation produced by the frozen visual encoder of the selected backbone into structured predictions and task-specialized feature groups organized by evidence type. For each target frame $T$, we construct a short temporal clip ending at that frame. This anchors evidence extraction at the target moment while using the preceding frames as local temporal context.

The visual encoder first extracts visual tokens from each frame, after which a lightweight spatiotemporal aggregation module produces a shared clip-level representation. Each evidence head is trained with its corresponding supervision signal to learn intermediate features tailored to a specific evidence type. These heterogeneous supervision signals act as a set of complementary task-specific probes, disentangling the shared visual representation into distinct evidence features. We define the clip-level intermediate representation before the final prediction layer of each head as its corresponding evidence feature group. Stage 1 therefore produces evidence at two levels: structured labels, prediction scores, and localization outputs at the semantic level, and task-specialized evidence feature groups at the feature level. Both are passed to Stage 2 for evidence auditing.

During training, the target frame provides clip-level supervision, while auxiliary frame-level supervision is applied to every frame in the clip. The visual encoder remains frozen, and only the lightweight spatiotemporal aggregation module and evidence branches are optimized. The overall training objective is
\[
\mathcal{L}_{\mathrm{ext}}
=
\sum_{\ell\in\{\mathrm{clip},\,\mathrm{frame}\}}
\lambda_{\ell}
\sum_{t\in\mathcal{T}}
\omega_{t}^{(\ell)}\mathcal{L}_{t}^{(\ell)} .
\]
Here, $\mathcal{T}$ denotes the dataset-specific evidence tasks (e.g., tool, action, and location), and $\mathcal{L}_{t}^{(\ell)}$ denotes the loss for task $t$ at level $\ell$, which can be a single-label classification, multi-label classification, or localization loss. The weights $\lambda_{\ell}$ and $\omega_{t}^{(\ell)}$ balance the supervision levels and tasks, respectively. The frame-level branches are used only for auxiliary training; only the clip-level structured predictions, their corresponding prediction scores, and the evidence feature groups are passed to Stage 2.

\subsection{Question-Aware Evidence Auditing}
\label{sec:evidence-auditing}
After the first stage, visual evidence has been 
organized into structured semantic predictions and task-specialized feature groups.
However, this representation alone is not enough for reliable surgical VQA: 
The extracted evidence may contain uncertain or irrelevant information, and different questions require different forms of surgical evidence.
Feeding all semantic predictions and feature streams directly into the MLLM would produce a noisy, question-agnostic input representation. To deal with this issue, the second stage performs question-aware auditing of the extracted first-stage evidence at both the semantic and feature levels. The audit is performed by the following three complementary components.

\textbf{Feature utility.}
The feature utility audit measures the utility of each first-stage evidence feature group for the current question. For each target task, we first project the evidence feature groups into a common dimensionality. For each task, a GateNet processes all feature groups at the sample level and produces weights normalized by softmax. The feature groups are reweighted accordingly, concatenated, and passed to a classifier that predicts the evidence label for the corresponding task. The GateNet and classifier are jointly trained using classification cross-entropy, together with a gate-entropy regularizer that encourages the model to select feature groups that contribute more strongly to the task. The classification objective therefore supervises the gating process, while the learned gate weights reflect the utility of each feature group for the task. At inference, the classification output is discarded. We select the gate distribution and include the mapped feature-group weights in the structure cue as utility scores.

\textbf{Reliability.}
The reliability audit estimates the trustworthiness of each item of first-stage evidence for the current sample. We cross-check different evidence types through their contextual consistency and concatenate the resulting consistency features with top-$k$ probabilities, probability margins, entropy, predicted labels, and spatial statistics to form a unified audit representation. This representation is fed into a shared lightweight multi-output MLP, whose sigmoid outputs produce a reliability score in $[0,1]$ for each evidence item. During training, we construct binary targets by comparing the first-stage predictions with their corresponding evidence annotations: exact matching is used for direct predictions, ground-truth inclusion for top-3 predictions, and a bounding-box IoU threshold for location predictions. The network is optimized using class-balanced focal loss. At inference, the first-stage outputs are transformed into the same audit representation and passed through the MLP to obtain a reliability score for each evidence type.

\textbf{Semantic question prior.}
The semantic question prior estimates the relevance of different evidence types to the current question. During training, we construct soft supervision targets from the QA annotations: the question category determines the primary evidence type, while labels and clinically meaningful keywords in the answer identify additional evidence dependencies. The resulting weights are normalized to form a probability distribution over the available evidence types. 
The question is encoded by the frozen text encoder, and its token representations are aggregated through mean pooling.
A lightweight MLP followed by softmax predicts this distribution and is trained using soft-label cross-entropy. At inference, the module receives only the question text and predicts its corresponding evidence-relevance distribution. The predicted distribution indicates which forms of semantic evidence should be prioritized during subsequent auditing and answer generation.

The audit produces a question-aware structure cue that begins with the semantic prior and associates each evidence item with reliability and feature-utility scores. Compared with the raw first-stage outputs, the structure cue is question-aware, reliability-aware, and directly inspectable. More importantly, its relevance and utility assessments are built directly on the task-specialized feature groups. The resulting structure cue transforms noisy, question-agnostic first-stage evidence into an explicit, auditable evidence bottleneck.

\subsection{Structure-Cue-Guided Answer Generation}
Unlike the classification-style perception of Stage 1, Stage 3 leverages the language and reasoning capabilities of the large language model to judge and reason over the evidence provided by the structure cue. We let the model answer under the joint constraint of the visual clip and the audited structure cue. It first uses the cue to determine which evidence is relevant to the question and how trustworthy each piece is, then cross-checks the evidence against the visual clip, and finally produces the answer. Rather than directly selecting an answer from a fixed label space, the model filters, weighs, and verifies the evidence. This evidence-grounded reasoning allows the evidence bottleneck to contribute to reasoning-intensive questions.

We illustrate this process with phase questions. The model first identifies the question type and uses basic evidence, such as normalized time, organ, and tool, to form candidate phases. It then evaluates the candidates using other structured evidence and the corresponding audit scores, and incorporates information from the visual clip to generate the final answer. This process makes the reasoning path from audited evidence to the final phase decision explicitly inspectable.

\subsection{Stage-Wise Training Strategy}
The three stages of SEAL are trained sequentially rather than jointly end-to-end. We first freeze the visual encoder of the selected backbone and optimize the lightweight MLPs in the evidence branches using $\mathcal{L}_{\mathrm{ext}}$, producing structured semantic predictions and task-specialized feature groups. We then freeze Stage~1 and train the three auditing modules to audit the first-stage outputs and construct question-aware structure cues. Finally, the structure cues and visual clips are used to construct the SFT data, and the answer VLM is fine-tuned with LoRA. Inference follows the same workflow: Stage~1 extracts the evidence, Stage~2 constructs the structure cue, and Stage~3 generates the answer.

\begin{table*}[!t]
\centering
\resizebox{\textwidth}{!}{
\begin{tabular}{llccc|ccccccc}
\toprule
Model & In. & Set. & OA & OF1 & Phase & Pres. & Count & List & Loc. & Organ & State \\
\midrule
Qwen3-VL & Image & ZS & 33.84 & 32.53 & 27.10/6.27 & 63.32/56.91 & 63.08/48.66 & 0.00/22.60 & 64.60/61.45 & 0.00/17.67 & 5.52/14.14 \\
LLaMA-3.2 & Image & ZS & 25.36 & 18.40 & 5.84/1.83 & 36.68/31.94 & 45.79/25.76 & 0.00/14.81 & 80.53/44.61 & 4.52/5.68 & 0.92/4.18 \\
LLaVA-1.5 & Image & ZS & 25.78 & 23.26 & 10.98/3.55 & 47.90/47.85 & 35.05/24.14 & 2.36/19.47 & 76.40/60.52 & 2.54/5.56 & 0.92/1.74 \\
SPHINX & Image & ZS & 18.13 & 20.14 & 2.57/0.39 & 59.58/57.29 & 12.15/9.39 & 2.06/11.70 & 31.27/30.98 & 3.11/3.11 & 11.35/28.12 \\
EndoChat & Image & ZS & 26.53 & 18.31 & 0.00/0.00 & 68.46/40.64 & 52.34/39.47 & 0.00/0.00 & 54.28/42.35 & 0.00/0.00 & 0.00/5.73 \\
Qwen3-VL & Video & ZS & 28.08 & 26.44 & 24.28/5.30 & 62.98/56.17 & 55.29/40.00 & 0.00/19.96 & 34.14/34.09 & 0.29/18.20 & 5.59/11.39 \\
SurgViVQA & Video & ZS & 1.02 & 1.24 & 0.00/0.00 & 5.12/6.84 & 0.00/0.00 & 0.00/0.00 & 1.52/1.84 & 0.00/0.00 & 0.00/0.00 \\
SurgVidLM & Video & ZS & 23.04 & 20.63 & 9.62/2.29 & 56.25/56.24 & 52.16/28.78 & 1.51/19.44 & 19.03/16.19 & 10.29/12.57 & 0.00/8.90 \\
Video-LLaVA & Video & ZS & 11.74 & 13.14 & 2.16/1.67 & 48.56/48.21 & 0.00/0.00 & 4.23/17.32 & 19.94/17.40 & 2.00/5.62 & 1.55/1.76 \\
\midrule
Qwen3-VL & Image & FT & 69.19 & 60.84 & 52.80/26.61 & 89.49/87.38 & 91.82/68.80 & 70.50/73.84 & 82.89/58.90 & 53.11/58.00 & 36.20/52.35 \\
LLaMA-3.2 & Image & FT & 67.98 & 58.86 & 48.60/27.25 & 92.52/91.27 & 89.02/66.56 & 66.96/72.76 & 80.53/44.61 & 52.54/57.34 & 38.34/52.25 \\
LLaVA-1.5 & Image & FT & 70.06 & 62.71 & 49.77/25.25 & 93.22/92.14 & 93.93/70.42 & 77.29/80.09 & 82.60/63.89 & 48.31/53.67 & 38.04/53.53 \\
SPHINX & Image & FT & 60.11 & 46.09 & 47.66/17.58 & 72.66/56.08 & 88.32/65.99 & 56.34/58.16 & 80.53/44.61 & 38.14/43.79 & 29.45/36.40 \\
EndoChat & Image & FT & 63.36 & 54.04 & 45.79/19.77 & 85.05/83.42 & 89.95/67.41 & 69.91/72.22 & 81.71/55.09 & 35.31/37.24 & 27.61/43.10 \\
Qwen3-VL & Video & FT & 70.49 & 62.04 & 53.37/32.18 & 93.51/92.55 & 90.38/67.61 & 74.02/76.94 & 81.57/53.04 & 51.43/56.19 & 42.86/55.75 \\
SurgViVQA & Video & FT & 19.17 & 20.66 & 0.00/0.00 & 59.27/52.29 & 20.24/14.48 & 0.30/5.59 & 36.89/36.51 & 9.54/31.02 & 2.51/4.74 \\
SurgVidLM & Video & FT & 67.35 & 58.28 & 50.96/27.25 & 90.62/89.33 & 81.73/60.48 & 71.30/74.52 & 81.27/44.83 & 50.29/55.81 & 40.06/55.75 \\
Video-LLaVA & Video & FT & 80.83 & 73.84 & 74.28/64.36 & 93.27/92.38 & \textbf{96.39/72.31} & 84.59/86.81 & 82.48/56.89 & 70.86/74.57 & 58.39/69.51 \\
\midrule
\textbf{SEAL-Qwen} & Video & Pipeline & \textbf{88.57} & \textbf{85.32} & \textbf{84.13/79.11} & \textbf{95.43/94.53} & 92.31/69.12 & \textbf{86.10/88.47} & \textbf{95.77/92.68} & \textbf{82.29/84.95} & \textbf{82.61/88.35} \\
\bottomrule
\end{tabular}
}
\caption{Main results on the CataractVQA test split. Phase, Tool Presence, Tool Count, and Tool Location are reported as Acc/macro-F1; Tool List, Organ, and Tool State are reported as semantic EM/set-F1. OA denotes Overall Acc and OF1 denotes Overall F1.  Bold indicates the best result in each column.}
\label{tab:cataract-main}
\end{table*}

\section{Experiments}

\subsection{Experimental Setup}

\textbf{Datasets.}
We evaluate SEAL on two surgical VQA datasets, CataractVQA and PSI-AVA. For CataractVQA, we follow the standard question types and templates of Surgical-VQA~\cite{seenivasan2022surgicalvqa} to generate seven types of QA pairs from frame-level annotations: organ, tool\_list, tool\_state, tool\_location, tool\_count, phase, and tool\_presence. The surgical cases are split into 15/6/6 for training, validation, and testing. The image setting contains 2,000 target images and 12,337 QA pairs. For the video setting, we construct a five-frame clip ending at each target frame, $[T-4,T-3,T-2,T-1,T]$, resulting in 1,946 clips and 12,134 QA pairs. The QA pairs of PSI-AVA~\cite{valderrama2022psiava} are obtained from PSI-AVA-VQA released by SurgicalGPT~\cite{seenivasan2023surgicalgpt} and cover four question types: phase, step, tool\_action, and tool\_location. Its surgical cases are split into 4/2/2 for training, validation, and testing. It uses only single-frame image inputs, comprising 2,244 images and 16,095 QA pairs. For both datasets, we combine the training and validation sets for model training and evaluate on the held-out test set.

\textbf{Evaluation metrics.}
Predictions are evaluated after semantic normalization rather than raw-string matching. Single-label questions report Acc and macro-F1; invalid or empty outputs are incorrect. Multi-label questions report semantic exact match (EM) and sample-wise set-F1, which averages the overlap between predicted and ground-truth label sets over samples. Overall Acc is accuracy over all samples, while Overall F1 is the unweighted mean across all question types. ZS and FT denote zero-shot and supervised fine-tuning.

\textbf{Baselines.}
We compare against two categories of methods: general-purpose MLLMs, including Qwen3-VL-8B~\cite{bai2025qwen3vl}, LLaMA-3.2-11B~\cite{grattafiori2024llama}, LLaVA-1.5-7B~\cite{liu2023llava}, SPHINX~\cite{lin2023sphinx}, and Video-LLaVA-7B~\cite{lin2024videollava}; and surgical-domain MLLMs, including EndoChat~\cite{wang2025endochat}, SurgViVQA~\cite{drago2026surgvivqa}, and SurgVidLM~\cite{wang2026surgvidlm}. The input modality of each model on CataractVQA is specified in Table~\ref{tab:cataract-main}, while all methods reported on PSI-AVA use image inputs. Each baseline is evaluated under both zero-shot and supervised fine-tuning settings. During fine-tuning, all methods use the same training data and training protocol as our method.

\textbf{Implementation details.}
We use Qwen3-VL-8B and Video-LLaVA-7B as the VLM backbones, with the same fine-tuning configuration across all experiments. The three stages of SEAL are trained sequentially. In Stages 1 and 2, the selected backbone remains frozen, and only the lightweight evidence branches and auditing modules are optimized. Their training objectives are described in the Method section, with additional results and implementation details in the extended version. All input frames are resized to \(224\times224\). For Stage 3, we use AdamW with an initial learning rate of \(1\times10^{-4}\), a cosine scheduler with a \(3\%\) warmup, and an effective batch size of 8 for one epoch. LoRA is applied only to the linear layers of the language model with \(r=8\) and \(\alpha=16\), while the vision tower and multimodal projector remain frozen.
\begin{table}[t]
\centering
\setlength{\tabcolsep}{3pt}
\small
\resizebox{\columnwidth}{!}{
\begin{tabular}{llccc}
\toprule
Backbone & Input & ZS & FT & SEAL \\
\cmidrule(lr){3-3}
\cmidrule(lr){4-4}
\cmidrule(lr){5-5}
 & & OA/OF1 & OA/OF1 & OA/OF1 \\
\midrule
Qwen3-VL & Image & 33.84/32.53 & 69.19/60.84 & 83.84/80.16 \\
Qwen3-VL & Video & 28.08/26.44 & 70.49/62.04 & \textbf{88.57/85.32} \\
Video-LLaVA & Image & 19.61/19.98 & 69.95/61.27 & 83.12/78.87 \\
Video-LLaVA & Video & 11.74/13.14 & 80.83/73.84 & 86.87/83.50 \\
\bottomrule
\end{tabular}
}
\caption{Backbone and input-modality analysis on the CataractVQA test split. Each entry reports Overall Acc/Overall F1. Bold indicates the best result.}
\label{tab:cataract-backbone}
\end{table}

\subsection{Main Results}

We evaluate SEAL from three perspectives. First, we conduct a unified comparison with general-purpose and surgical-domain multimodal models on CataractVQA, and examine whether the framework is model-agnostic by varying the vision-language backbone and input modality. Second, we evaluate whether the framework generalizes to a different surgical dataset and question taxonomy on PSI-AVA. Finally, we use ablation studies to analyze the contributions of evidence extraction, evidence auditing, and answer generation.

\subsubsection{Main Results on CataractVQA}

Table~\ref{tab:cataract-main} summarizes the results of all methods on CataractVQA, including zero-shot evaluation, supervised fine-tuning under a unified training protocol, and our best-performing SEAL configuration. The zero-shot results show that existing general-purpose and surgical-domain models struggle to solve structured surgical VQA directly. Their Overall Acc ranges from only 1.02 to 33.84. After supervised fine-tuning with the same data and training settings, most baselines improve to approximately 60--81 Overall Acc, demonstrating the value of domain supervision. Nevertheless, directly mapping surgical images or videos to answers remains insufficient for complex evidence organization and reasoning.

In contrast, the best-performing SEAL configuration achieves 88.57 Overall Acc and 85.32 Overall F1, outperforming the strongest fine-tuned baseline by 7.74 and 11.48 percentage points, respectively. Specifically, it achieves accuracies of 84.13, 95.77, and 82.29 on Phase, Tool Location, and Organ, exceeding the strongest fine-tuned video baseline by 9.85, 13.29, and 11.43 percentage points, respectively. These results show that explicitly organizing visual evidence improves both overall accuracy and performance balance across question types.

Table~\ref{tab:cataract-backbone} further shows that these improvements are not tied to a single backbone or input modality. SEAL increases Overall Acc/F1 from 69.19/60.84 to 83.84/80.16 for Qwen3-VL with image input, and from 70.49/62.04 to 88.57/85.32 with video input. Similarly, for Video-LLaVA, SEAL improves the scores from 69.95/61.27 to 83.12/78.87 with image input, and from 80.83/73.84 to 86.87/83.50 with video input. These consistent improvements across both backbones and input modalities indicate that the gains primarily arise from the overall framework rather than from optimization for a specific model or modality.

\begin{figure}[!t]
    \centering
    \includegraphics[width=\columnwidth]{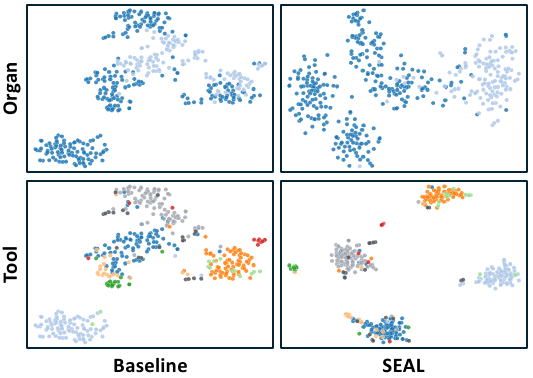}
    \caption{Feature-space comparison between the baseline and Stage 1 of SEAL. SEAL organizes task-specialized features into more distinct class clusters than the baseline.}
    \label{fig:feature-disentanglement}
\end{figure}

\begin{figure}[!t]
    \centering
    \includegraphics[width=\columnwidth]{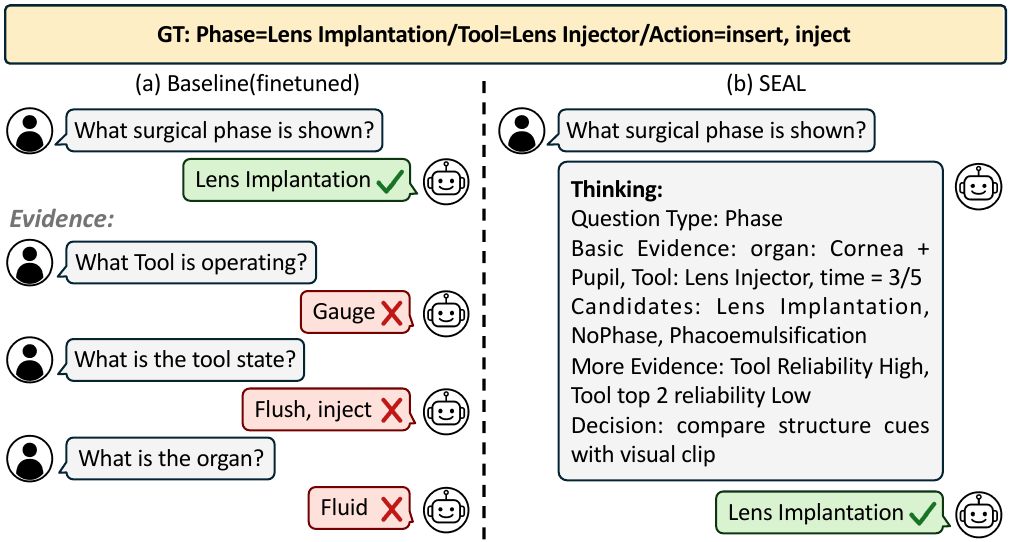}
    \caption{Qualitative comparison of answer and evidence consistency.}
    \label{fig:evidence-consistency}
\end{figure}

Both figures use Qwen3-VL-8B as the baseline, and the colors in Figure~\ref{fig:feature-disentanglement} indicate ground-truth classes. Figure~\ref{fig:feature-disentanglement} shows that the features produced by Stage 1 form more clearly separated clusters than those of the baseline, indicating better organization of task-specialized features. In Figure~\ref{fig:evidence-consistency}, the baseline predicts the correct phase but relies on incorrect supporting evidence, whereas SEAL produces both the correct answer and an evidence trace consistent with the annotations.

\begin{table}[!t]
\centering
\setlength{\tabcolsep}{3pt}
\resizebox{\columnwidth}{!}{%
\begin{tabular}{llcccccc}
\toprule
Model & Set. & OA & OF1 & Phase & Step & Action & Location \\
\midrule
EndoChat    & ZS & 23.45 & 11.14 & 0.00  & 0.00  & 0.08 & 66.05 \\
LLaMA-3.2   & ZS & 13.37 & 6.67  & 13.48 & 0.39  & 1.52 & 30.50 \\
LLaVA-1.5   & ZS & 21.27 & 10.90 & 28.71 & 8.59  & 1.52 & 43.15 \\
Qwen3-VL    & ZS & 12.38 & 4.95  & 0.00  & 3.12  & 1.12 & 32.51 \\
Video-LLaVA & ZS & 11.13 & 3.29  & 0.00  & 0.00  & 1.44 & 29.94 \\
\midrule
EndoChat    & FT & 42.96 & 17.36 & 29.49 & 29.49 & 28.42          & 68.53 \\
LLaMA-3.2   & FT & 47.64 & 25.29 & 37.70 & 33.40 & \textbf{30.26} & 74.94 \\
LLaVA-1.5   & FT & 48.55 & 26.21 & 41.80 & 29.69 & 29.30          & \textbf{78.30} \\
Qwen3-VL    & FT & 47.36 & 23.85 & 38.48 & 28.71 & 29.06          & 76.94 \\
Video-LLaVA & FT & 46.91 & 22.44 & 35.16 & 29.49 & 29.14          & 76.62 \\
\midrule
\textbf{SEAL} & Pipe &
\textbf{50.88} & \textbf{35.86} & \textbf{52.93} &
\textbf{42.97} & 29.22 & 74.94 \\
\bottomrule
\end{tabular}%
}
\caption{Results on the PSI-AVA test set. Question-type columns report accuracy. OA denotes Overall Acc and OF1 denotes Overall F1. Bold indicates the best result in each column.}
\label{tab:psiava}
\end{table}

\subsubsection{Cross-Dataset Generalization on PSI-AVA}
To assess the applicability of SEAL across surgical procedures and question taxonomies, we retrain and evaluate the framework on PSI-AVA. As on CataractVQA, the baselines perform poorly under zero-shot evaluation and benefit from supervised fine-tuning. SEAL achieves the best Overall Acc/F1 of 50.88/35.86, exceeding the strongest fine-tuned baseline by 2.33 and 9.65 percentage points, respectively. Its gains are particularly pronounced on Phase and Step, where it outperforms the strongest baselines by 11.13 and 9.57 points, suggesting that structured evidence is especially beneficial for questions requiring logical reasoning. The smaller gains than on CataractVQA may result from fewer fine-grained PSI-AVA annotations for supervising evidence extraction and auditing, indicating that performance still depends partly on the availability of intermediate-process supervision.

\subsubsection{Ablation Study}

To analyze the contribution of each pipeline stage, we selectively enable or disable Stage 1 evidence extraction, Stage 2 evidence auditing, and Stage 3 structure-cue-guided answer generation on the CataractVQA test split, and report Overall Acc and Overall F1. In the extraction-only variant, the classification outputs of Stage 1 are directly mapped to VQA answers. In the generation-only variant, the VLM receives only the video clip and question, and generates the final answer using a unified Thinking template that considers relevant visual factors, including instruments, organs, actions, locations, and surgical phases. In the extraction-plus-generation variant, the VLM reasons over the raw structured evidence produced by Stage 1 without using any learned auditing signals. The full model enables all three stages. All other settings are kept fixed.

\begin{table}[t]
\centering
\setlength{\tabcolsep}{4pt}
\small
\begin{tabular}{ccccc}
\toprule
Ext. & Audit & Ans. & OA & OF1 \\
\midrule
$\checkmark$ & &  & 69.17 & 66.19 \\
 &  & $\checkmark$ & 68.51 & 63.15 \\
$\checkmark$ &  & $\checkmark$ & 85.75 & 82.91 \\
$\checkmark$ & $\checkmark$ & $\checkmark$ & \textbf{88.57} & \textbf{85.32} \\
\bottomrule
\end{tabular}
\caption{Ablation results on the CataractVQA test split. Ext., Audit, and Ans. denote evidence extraction, evidence auditing, and answer generation, respectively. Bold indicates the best result in each column.}
\label{tab:ablation}
\end{table}

When only the generation model is used, Overall Acc/F1 is 68.51/63.15. Adding structured evidence extraction raises the scores to 85.75/82.91, corresponding to improvements of 17.24 and 19.76 percentage points. This indicates that explicitly extracting surgical evidence and providing it to the VLM is the primary source of the overall performance gain.

Further adding Stage 2 evidence auditing increases Overall Acc/F1 to 88.57/85.32, improving upon the unaudited raw-evidence setting by 2.82 and 2.41 percentage points, respectively. Compared with the generation-only setting, the complete pipeline improves the two metrics by 20.06 and 22.17 percentage points, validating the effectiveness of jointly modeling evidence extraction, evidence auditing, and answer generation.

\section{Conclusion}

This paper revisits the black-box formulation of surgical VQA, in which visual evidence selection, evidence auditing, and reasoning remain hidden within internal representations. We present SEAL, an explicit evidence-bottleneck pipeline that transforms surgical video representations into structured semantic evidence and task-specialized feature groups, audits the resulting evidence in terms of question relevance, reliability, and feature utility, and conditions the VLM on an audited structure cue. Unlike post-hoc explanations, this cue is produced before and directly participates in answer generation. Experiments on CataractVQA and PSI-AVA demonstrate consistent gains across different answer backbones and image/video inputs, while ablations show that evidence extraction provides the primary improvement and evidence auditing yields additional gains. These results indicate that explicitly organizing and auditing visual evidence can improve both predictive performance and the traceability of answer evidence. The current framework remains partly dependent on fine-grained intermediate supervision. Future work will reduce this dependency, extend SEAL to additional procedures and question types, and develop clarification or abstention mechanisms for unreliable evidence.

\begin{small}
\bibliography{aaai2027}
\end{small}

\clearpage
\setlength{\textwidth}{5in}
\setlength{\oddsidemargin}{0.75in}
\setlength{\evensidemargin}{0.75in}
\setlength{\topmargin}{\dimexpr0.65in-1in-\headheight-\headsep\relax}
\setlength{\textheight}{\dimexpr\paperheight-1.3in-\footskip\relax}
\onecolumn
\raggedbottom
\setcounter{secnumdepth}{1}
\makeatletter
\renewcommand\normalsize{\@setfontsize\normalsize{11}{13.6}}
\makeatother
\normalsize
\captionsetup{skip=4pt}
\pagestyle{plain}

\appendix
\section{Additional Experiments}
\label{app:rebuttal}

All final-QA experiments below use the five-frame CataractVQA test set with 2,582 questions. We report Overall Accuracy (OA) and Overall F1 (OF1) in percent. SEAL uses Qwen3-VL-8B, and SEAL-LLaVA uses Video-LLaVA-7B.

\subsection{A.1 Supervision-Matched and Agent Baselines}
\label{app:matched}

To examine whether intermediate labels alone explain the performance gain, we compare two ways of using the same intermediate annotation source as SEAL: \textbf{Multi-task} adds evidence-prediction tasks to QA training, while \textbf{CoT} learns to generate an evidence chain before the final answer. We also evaluate a CataractVQA adaptation of \textbf{Surgical AI Copilot}~\cite{surgicalaicopilot2026}, using a Qwen2.5-1.5B planner and a retrained Video-LLaVA-7B QA worker. This adaptation evaluates the VQA tool path.

\begin{table}[htbp]
\centering
\small
\setlength{\tabcolsep}{2.2pt}
\renewcommand{\arraystretch}{1.12}
\makebox[\textwidth][c]{%
\resizebox{1.45\textwidth}{!}{%
\begin{tabular}{@{}llrr*{7}{c}@{}}
\toprule
Method & \shortstack[l]{Answer\\backbone} & OA & OF1 & Phase & Presence & Count & List & Location & Organ & State \\
\midrule
Surgical AI Copilot & Video-LLaVA-7B & 83.46 & 79.43 & 78.37/72.20 & 94.47/93.73 & 95.67/71.74 & 87.61/89.38 & 83.69/76.04 & 75.43/80.95 & 64.29/71.95 \\
SEAL-LLaVA (paper) & Video-LLaVA-7B & \textbf{86.87} & \textbf{83.50} & 78.61/71.67 & 95.91/95.17 & 90.87/67.99 & 86.10/89.98 & 92.45/87.53 & 78.86/83.62 & 84.47/88.56 \\
\midrule
Multi-task & Qwen3-VL-8B & 75.87 & 69.90 & 64.42/53.51 & 94.23/93.34 & 93.27/69.89 & 76.44/78.55 & 82.18/64.37 & 62.29/66.86 & 52.17/62.78 \\
CoT & Qwen3-VL-8B & 75.68 & 70.02 & 62.02/50.22 & 96.88/96.26 & 92.07/68.89 & 74.92/76.94 & 81.57/70.56 & 62.29/66.24 & 54.04/61.02 \\
SEAL (paper) & Qwen3-VL-8B & \textbf{88.57} & \textbf{85.32} & 84.13/79.11 & 95.43/94.53 & 92.31/69.12 & 86.10/88.47 & 95.77/92.68 & 82.29/84.95 & 82.61/88.35 \\
\bottomrule
\end{tabular}%
}%
}
\caption{Overall and per-type QA results, grouped by answer backbone. Per-type columns report Acc/F1 (\%). Multi-task and CoT use intermediate supervision; Copilot is an agent baseline.}
\label{tab:matched}
\end{table}

Multi-task and CoT reach 75.87 and 75.68 OA, compared with 88.57 for SEAL. With Video-LLaVA as the answer backbone, SEAL-LLaVA reaches 86.87 OA versus 83.46 for the adapted Copilot. Under these settings, directly adding intermediate-label supervision or a planning stage does not recover the performance of SEAL's explicit evidence pipeline.

\subsection{A.2 Causal Dependence on the Structure Cue}
\label{app:cue}

We freeze the trained SEAL model and intervene on its inference input. We remove the video, remove the cue, or replace the cue with one from another surgical case. In a separate oracle run, we replace available predicted cue labels with ground-truth intermediate evidence.

\begin{table}[htbp]
\centering
\small
\begin{tabular}{lrr}
\toprule
Input at inference & OA & OF1 \\
\midrule
SEAL (paper) & 88.57 & 85.32 \\
\midrule
Remove video & 75.60 & 69.93 \\
Remove cue & 18.24 & 4.62 \\
Video + perturbed cue & 35.48 & 28.91 \\
Video + oracle cue & \textbf{98.10} & \textbf{97.31} \\
\bottomrule
\end{tabular}
\caption{Input interventions on a frozen SEAL model using Qwen3-VL-8B.}
\label{tab:cue}
\end{table}

Perturbed cues yield 35.48 OA, while oracle evidence yields 98.10 OA. Removing the cue is more damaging than removing the video. These interventions show that cue content affects answer generation, supporting its role as an input to the decision process rather than only a post-hoc explanation. This also indicates that the model relies on both the cue and the video.

\subsection{A.3 Quantifying Auditability}
\label{app:audit}

We quantify auditability through evidence correctness and reliability (Rel). Evidence agreement with ground-truth annotations is 80.3\%. On phase questions, evidence accuracy is 90.9\% when the final answer is correct and 58.7\% when it is wrong, linking answer errors to evidence quality. Across the six evidence outputs with raw-confidence comparators, Rel has a lower mean expected calibration error (ECE; 15 equal-width bins) than raw maximum probability: 0.075 versus 0.159. Retaining the highest-scoring 50\% of evidence within each output reduces the mean evidence error rate from 19.2\% to 4.6\%.

For utility (Util), we keep the video, question, and answer model fixed and delete one evidence group: the highest-utility group, a randomly selected group, or the lowest-utility group. Repeated mentions of the selected group are removed together.

\begin{table}[htbp]
\centering
\small
\begin{tabular}{lrr}
\toprule
Cue condition & OA & OF1 \\
\midrule
SEAL (paper) & 88.57 & 85.32 \\
Delete highest-utility evidence & 45.04 & 33.17 \\
Delete random evidence & 73.63 & 57.53 \\
Delete lowest-utility evidence & 83.46 & 76.37 \\
\bottomrule
\end{tabular}
\caption{Utility-guided deletion of evidence from the cue. Model weights and visual inputs are fixed.}
\label{tab:utility_deletion}
\end{table}

Deleting the highest-utility evidence causes the largest performance drop, followed by random deletion and deletion of the lowest-utility evidence. This supports the utility ranking as an indicator of which cue evidence matters more for the final answer.

\subsection{A.4 Stage and Individual Audit-Module Ablations}
\label{app:ablation}

We report the stage-level results from Table~4 of the main paper and separately trained variants containing one audit submodule. The single-module variants use the same generic cue and training-target template.

\begin{table}[htbp]
\centering
\small
\begin{tabular}{lrr}
\toprule
Configuration & OA & OF1 \\
\midrule
\multicolumn{3}{l}{\textit{Stage-level}} \\
Answer only (no evidence) & 68.51 & 63.15 \\
Evidence without audit & 85.75 & 82.91 \\
Full SEAL & \textbf{88.57} & \textbf{85.32} \\
\midrule
\multicolumn{3}{l}{\textit{Individual-module runs}} \\
Evidence without audit & 85.75 & 82.91 \\
\quad + Semantic prior & 85.94 & 83.04 \\
\quad + Reliability & 86.21 & 83.28 \\
\quad + Utility & 86.41 & 83.48 \\
\bottomrule
\end{tabular}
\caption{Stage and individual-module ablations.}
\label{tab:ablation_full}
\end{table}

Each single-module variant scores slightly above Evidence without audit. Full SEAL improves OA by 2.82 points over the unaudited reference. These results support the effectiveness of the stage-wise design and the submodule design in Stage 2.

\clearpage
\section{Additional Stage 3 VLM Outputs}

The qualitative example in the main paper shows that a correct phase answer does not necessarily imply correct supporting evidence. This section provides additional qualitative examples and a complete raw Stage 3 output to show how the model uses audited cues when evidence conflicts.

\begin{center}
\centering
\renewcommand{\arraystretch}{0.90}
\makebox[\textwidth][c]{%
\resizebox{1.35\textwidth}{!}{%
\begin{tabular}{@{}llll@{}}
\toprule
\textbf{Question Type} & \textbf{Ground Truth} & \textbf{Baseline} & \textbf{SEAL} \\
\midrule
\multicolumn{4}{@{}l}{\textbf{\texttt{img\_000638} (\texttt{case\_5063}, 10 s)}} \\
Organ & cornea & posterior capsule & cornea \\
Tool & Incision Knife & Incision Knife & Incision Knife \\
State & cut & inject & cut \\
Location & right-bottom & right-bottom & right-bottom \\
Count & 1 & 1 & 1 \\
Phase & Incision & Incision & Incision \\
Capsulorhexis Forceps Presence & no & no & no \\
\midrule
\multicolumn{4}{@{}l}{\textbf{\texttt{img\_000661} (\texttt{case\_5063}, 125 s)}} \\
Organ & nucleus & nucleus & nucleus \\
Tool & Spatula; Phacoemulsification Tip & Spatula; Phacoemulsification Tip & Spatula; Phacoemulsification Tip \\
State & emulsify; aspirate & stabilize & emulsify; aspirate \\
Location & left-bottom & right-bottom & left-bottom \\
Count & 2 & 2 & 2 \\
Phase & Phacoemulsification & Phacoemulsification & Phacoemulsification \\
Capsulorhexis Forceps Presence & no & no & no \\
\midrule
\multicolumn{4}{@{}l}{\textbf{\texttt{img\_002145} (\texttt{case\_5340}, 125 s)}} \\
Organ & nucleus & nucleus & nucleus \\
Tool & Spatula; Phacoemulsification Tip & Spatula; Irrigation-Aspiration & Spatula; Phacoemulsification Tip \\
State & stabilize & emulsify; aspirate & stabilize \\
Location & right-bottom & right-bottom & right-bottom \\
Count & 2 & 2 & 2 \\
Phase & Phacoemulsification & Phacoemulsification & Phacoemulsification \\
Incision Knife Presence & no & no & no \\
\bottomrule
\end{tabular}%
}
}
\captionof{table}{Three CataractVQA cases.}
\label{tab:supp-stage3-cases}
\end{center}

\subsection{Complete Raw Output}

We reproduce the complete Stage 3 output for \texttt{CASE007\_06234}. The phase cue \texttt{control\_pediculos} has low reliability (0.255). After reasoning over the available evidence, Stage 3 infers the ground-truth phase \texttt{rec\_\allowbreak cuello\_\allowbreak vesical}.

\begin{lstlisting}[basicstyle=\scriptsize\ttfamily,aboveskip=0.25\baselineskip]
Question type: phase
Relevant structure cues: tool: label=large needle driver; feature_utility=0.056; reliability=0.578; tool-location: label=not_available; feature_utility=0.007; reliability=0.586; tool-action: label=not_available; feature_utility=0.007; reliability=0.554; phase: label=control_pediculos; feature_utility=0.777; reliability=0.255; step: label=diseccion_denon; feature_utility=0.095; reliability=0.410; tool-count: label=2; feature_utility=0.037; reliability=0.417
Reasoning: use the coarse phase evidence together with visible tools, actions, and the image context; prefer cues with higher reliability and feature utility when evidence conflicts.
Final answer: rec_cuello_vesical
\end{lstlisting}

\noindent\begin{minipage}{\linewidth}
\subsection{Stage 3 Input and Output Template}

The following compact template summarizes the Stage 3 input and structured output for phase recognition. Angle brackets denote content placeholders.

\noindent Input
\begin{lstlisting}[basicstyle=\scriptsize\ttfamily,aboveskip=0.25\baselineskip,escapeinside={(*@}{@*)}]
<video: five-frame surgical clip>
Question: <question>

Structure cues:
  Semantic question prior:
    tool=<(*@$p_1$@*)>; location=<(*@$p_2$@*)>; organ=<(*@$p_3$@*)>;
    action=<(*@$p_4$@*)>; phase=<(*@$p_5$@*)>

  Audited evidence:
    <evidence_type>:
      label=<prediction>;
      feature_utility=<u>;
      reliability=<r>

  Evidence fields:
    tool / action / organ
      (*@$\rightarrow$@*) <predicted labels>
    tool-count
      (*@$\rightarrow$@*) <number of instruments>
    top3-tool / top3-action
      (*@$\rightarrow$@*) [(<candidate>, <confidence>)](*@$_{1:3}$@*)
    tool-location
      (*@$\rightarrow$@*) <target tool, selected tool, spatial region>
    tool-bbox
      (*@$\rightarrow$@*) <selected tool, normalized box, region, source>
    time
      (*@$\rightarrow$@*) <elapsed time, total duration, relative position>
\end{lstlisting}

\medskip
\noindent Output
\begin{lstlisting}[basicstyle=\scriptsize\ttfamily,aboveskip=0.25\baselineskip,escapeinside={(*@}{@*)}]
Question type: phase

normalized time + organ + tool:
  normalized_position=<(*@$\tau$@*)>; time_bucket=<b>;
  organ=<anatomical structures>; tool=<instruments>

candidates:
  [<phase candidate 1>, <phase candidate 2>, <phase candidate 3>]

More Evidence:
  <semantic prior and evidence records,
   including utility and reliability>

Decision:
  <context-guided candidate refinement;
   visual(*@\textrm{\textendash}@*)cue consistency assessment;
   evidence-supported phase selection>

Final answer: <predicted surgical phase>
\end{lstlisting}
\end{minipage}

\section{Feature-Space Comparison}

The main paper uses organ and tool as representative examples of the feature organization produced by Stage 1. Here, we extend the analysis to five evidence tasks to examine whether this effect generalizes to other evidence branches. Each row corresponds to one evidence task, with colors indicating ground-truth classes. The 2D visualizations are generated using t-SNE, silhouette scores are computed in the 50-dimensional PCA space, and $\Delta$ denotes the SEAL score minus the baseline score.

\begin{center}
    \includegraphics[width=\linewidth,height=0.70\textheight,keepaspectratio]{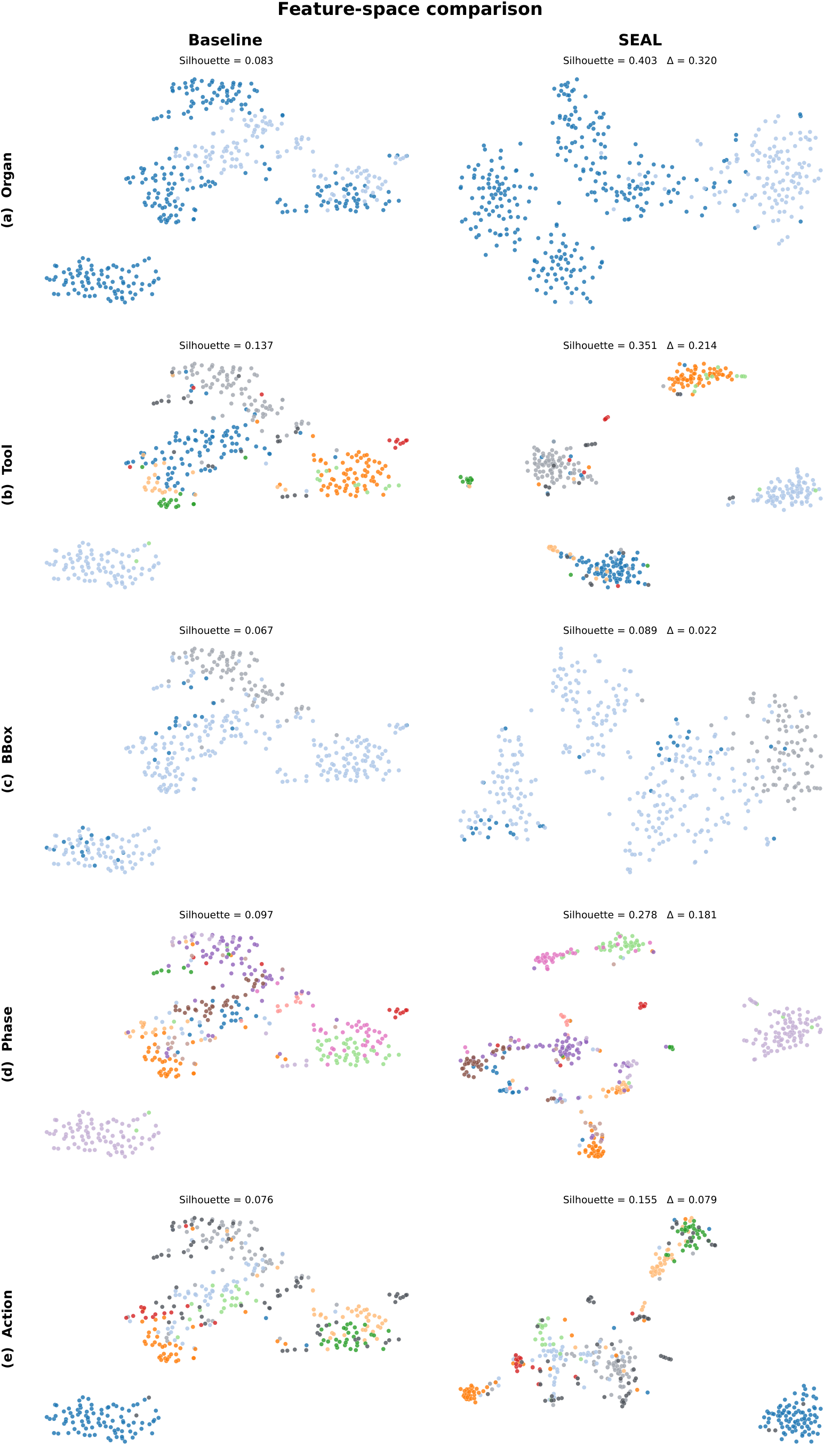}
    \captionof{figure}{Feature-space comparison.}
    \label{fig:supp-feature-space}
\end{center}

\clearpage

\section{Implementation and Evaluation Details}

We select CataractVQA and PSI-AVA because both provide relatively comprehensive multilevel annotations for images or short video clips and include questions that require integrating multiple types of surgical evidence. We resize all input frames to \(224\times224\) and extract visual tokens using the frozen visual encoder of the selected backbone. CataractVQA is evaluated with either a single image or a five-frame clip \([T-4,T-3,T-2,T-1,T]\), whereas PSI-AVA uses a single image. The lightweight evidence extractor is trained using classification, multi-label classification, and localization losses. We use AdamW with a batch size of 64 and train the extractor for 150 epochs. On CataractVQA, both the visual aggregation module and the evidence branches use a learning rate of \(1\times10^{-4}\) with a weight decay of \(1\times10^{-2}\). On PSI-AVA, their learning rates are \(1\times10^{-4}\) and \(2\times10^{-4}\), respectively, with a weight decay of \(1\times10^{-4}\). The video setting uses both clip-level supervision and auxiliary frame-level supervision, while the image setting uses only single-frame supervision.

After training Stage 1, we freeze it and train the three evidence-auditing modules separately. The semantic question prior uses the frozen text encoder of the corresponding backbone and is trained for 5 epochs with soft-label cross-entropy and a batch size of 128. The reliability module is trained for 40 epochs with a batch size of 32. We use class-balanced focal loss on CataractVQA and class-balanced binary cross-entropy on PSI-AVA, with an IoU threshold of 0.5 for localization reliability. The feature utility module is trained for 30 epochs using cross-entropy with entropy regularization, with batch sizes of 32 and 64 on CataractVQA and PSI-AVA, respectively. All three modules use AdamW with a learning rate of \(1\times10^{-3}\) and a weight decay of \(1\times10^{-4}\).

We construct the SFT data using the visual inputs and structure cues generated for the combined training and validation cases. Qwen3-VL-8B and Video-LLaVA-7B are used as the answer VLMs. Each answer VLM is fine-tuned for one epoch using AdamW and LoRA, with a learning rate of \(1\times10^{-4}\), zero weight decay, and an effective batch size of 8. LoRA is applied to the linear layers of the language model with a rank of 8, while the vision tower and multimodal projector remain frozen. Training uses BF16 precision, and each experiment is conducted on a single NVIDIA A100-SXM4 80GB GPU. Hyperparameters are selected from a small set of candidate configurations, with stable and efficient training on the available GPU resources as the selection criterion. The default random seed is set to 42.

To ensure a fair comparison at the answer-model level, all supervised fine-tuning baselines and SEAL use the same training data and fine-tuning protocol and are trained for only one epoch. The larger numbers of epochs in Stages 1 and 2 are used only to optimize the lightweight evidence extraction and auditing modules built on frozen backbone representations; neither the visual backbone nor the answer VLM is updated during these stages. Their epoch counts are therefore not directly comparable to those of large-model fine-tuning, but instead represent method-specific lightweight training overhead without increasing the fine-tuning budget of the answer VLM.

\clearpage

Overall Accuracy (OA) is the proportion of semantically correct predictions across all test samples, while Overall F1 (OF1) is the unweighted mean of the F1 scores across all question types. They measure overall correctness and balanced performance across question types, respectively. For multi-label questions, we use semantic Exact Match (EM) to determine whether the predicted set exactly matches the ground-truth set, because missing or additional answer items may have practical significance in medical settings. We also report sample-wise set-F1, a commonly used F1 measure for multi-label evaluation. For sample $i$, it is defined as
\[
\mathrm{set\text{-}F1}_i=\frac{2|P_i\cap G_i|}{|P_i|+|G_i|},
\]
where $P_i$ and $G_i$ denote the predicted and ground-truth label sets, respectively. The numerator is twice the number of labels shared by the two sets, while the denominator is the sum of their numbers of labels. Therefore, set-F1 measures their overlap while assigning partial credit to partially correct predictions. When both sets are empty, the model correctly predicts that no label is present, and the score is set to 1. When only one set is empty, the prediction and ground truth have no matching labels, and the score is set to 0. The final score is averaged over all samples. The main experimental results are based on three runs, and the standard deviations of OA and OF1 for the main SEAL configuration are 0.32 and 0.44, respectively.

\textbf{Semantic prior soft targets.} Starting from small initial weights, we add \(x\) to the primary evidence type indicated by the question category. We add \(y\) to evidence types identified through question-type cues, answer labels, or clinical keywords, then normalize the weights. For example, given the question ``What is the surgical phase?'' and the answer ``Lens implantation'', the question asks about phase and the answer names a phase, while ``lens'' also identifies an anatomical structure. Both phase and organ evidence therefore receive higher weights. The prior learns to predict these weights from the question alone.

\section{CataractVQA Data Sample}

Figure~\ref{fig:supp-cataract-sample} presents one frame from CataractVQA, and Table~\ref{tab:supp-cataract-sample} lists all seven question-answer pairs associated with this frame. The questions and ground-truth answers are presented in their original form, without normalization or rewriting.

\begin{center}
    \includegraphics[width=0.55\linewidth]{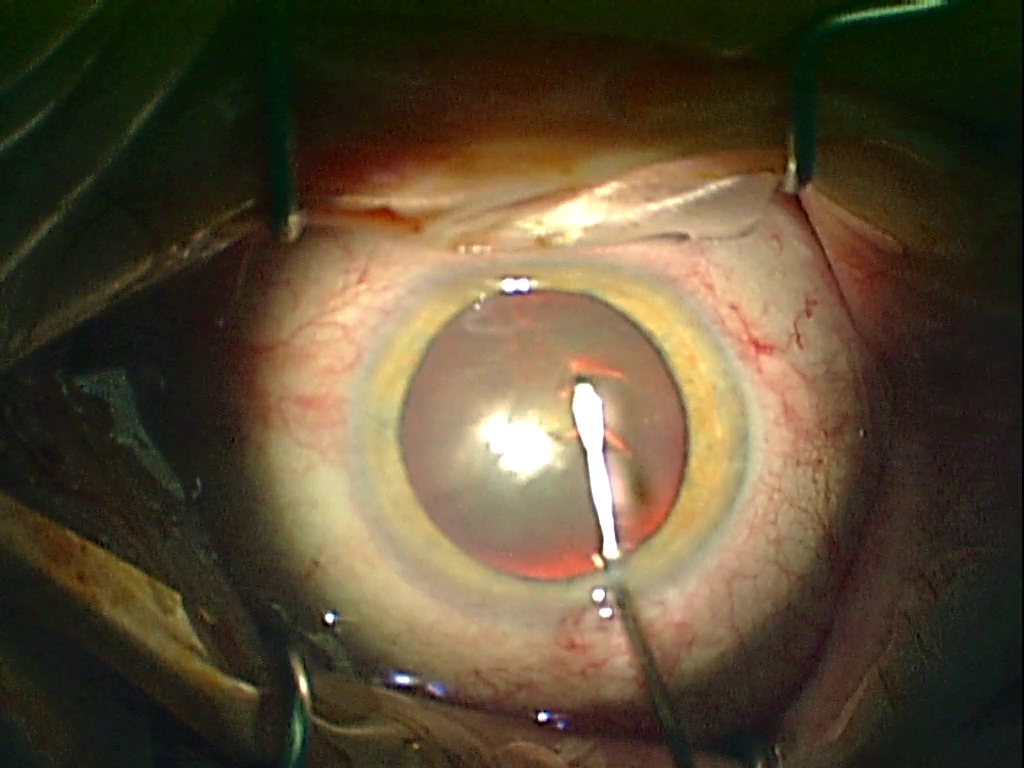}
    \captionof{figure}{A CataractVQA frame from \texttt{case\_5013} at 40 s (\texttt{img\_000010}).}
    \label{fig:supp-cataract-sample}
\end{center}

\begin{center}
\small
\renewcommand{\arraystretch}{1.08}
\begin{tabular}{@{}L{0.19\textwidth}L{0.34\textwidth}L{0.39\textwidth}@{}}
\toprule
\textbf{Question Type} & \textbf{Original Question} & \textbf{Ground-Truth Answer} \\
\midrule
\texttt{organ} & what organ is being operated? & anterior capsule \\
\texttt{tool\_list} & what tools are operating the organ? & the tools operating are Capsulorhexis Cystotome \\
\texttt{tool\_state} & what is the state of tool? & tear \\
\texttt{tool\_location} & where is tool located? & right-bottom \\
\texttt{tool\_count} & how many tools are operating? & 1 \\
\texttt{phase} & what is the phase of image? & Capsulorhexis \\
\texttt{tool\_presence} & is Irrigation-Aspiration used in Capsulorhexis? & no \\
\bottomrule
\end{tabular}
\captionof{table}{All seven question-answer pairs associated with \texttt{img\_000010}. Questions and answers are reproduced verbatim from the original CataractVQA data.}
\label{tab:supp-cataract-sample}
\end{center}


\end{document}